\PassOptionsToPackage{table}{xcolor}
\documentclass[10pt,twocolumn,letterpaper]{article}
\usepackage{iftex}
\ifPDFTeX
  \usepackage[T1]{fontenc}
  \usepackage{textcomp}
\fi

\usepackage[pagenumbers]{cvpr} 

\definecolor{cvprblue}{rgb}{0.21,0.49,0.74}
\usepackage[pagebackref,breaklinks,colorlinks,allcolors=cvprblue]{hyperref}
\usepackage{capt-of}
\usepackage[most]{tcolorbox}
\newtcblisting{promptbox}[1]{
  listing only, breakable, enhanced,
  colback=gray!4, colframe=black!55, boxrule=0.4pt, arc=1.2pt,
  left=3pt, right=3pt, top=2pt, bottom=2pt,
  title={#1}, fonttitle=\bfseries\scriptsize,
  colbacktitle=black!55, coltitle=white,
  title after break={#1 (cont.)},
  listing options={basicstyle=\scriptsize\ttfamily,
    breaklines=true, breakatwhitespace=true,
    columns=fullflexible, keepspaces=true, upquote=true,
    numbers=none},
  before skip=5pt, after skip=5pt}
\usepackage{algorithm}
\usepackage{algpseudocode}
\usepackage{graphicx}
\usepackage{amsmath,amssymb,amsfonts}
\usepackage{booktabs}

\definecolor{grpTrained}{HTML}{F2EDE4}  
\definecolor{grpVLM}{HTML}{EDF1F7}      
\definecolor{grpOurs}{HTML}{E3EEF9}     
\definecolor{hlrow}{HTML}{CFE3F7}       
\definecolor{winred}{HTML}{B00020}      
\definecolor{losblue}{HTML}{0B5394}     

\colorlet{hl}{hlrow}                   
\definecolor{oursbg}{HTML}{FFF2CC}   
\definecolor{grpbg}{HTML}{F3F3F3}
\definecolor{hdA}{HTML}{DAE8FC}      
\definecolor{hdB}{HTML}{E8DFF0}      
\definecolor{hdC}{HTML}{FFE6CC}      
\definecolor{gaincol}{HTML}{2E7D32}

\providecommand{\na}{\textcolor{gray!70}{--}}
\providecommand{\sbest}[1]{\underline{#1}}
\providecommand{\grp}[1]{\rowcolor{grpbg}\multicolumn{14}{l}{\scriptsize\textit{#1}}\\}

\usepackage{newfloat}
\usepackage{listings}
\DeclareCaptionStyle{ruled}{labelfont=normalfont,labelsep=colon,strut=off} 
\floatstyle{ruled}
\newfloat{listing}{tb}{lst}{}
\floatname{listing}{Listing}

\usepackage{booktabs}
\def\confName{CVPR}
\def\confYear{2027}

\title{CourtCode: When and What — Thinking with a Spatiotemporal Code for VLM-Grounded Basketball Event Understanding}

\author{
\textbf{Zhengyi Lu} \quad
\textbf{Aswini Sivakumar} \quad
\textbf{Lanyu Xu} \quad
\textbf{Yao Qiang} \\
Department of Computer Science and Engineering, Oakland University \\
Rochester, MI 48309 \\
{\tt\small \{zhengyilu, aswinisivakumar, lxu, qiang\}@oakland.edu}
}
\begin{document}
\twocolumn[{%
\renewcommand\twocolumn[1][]{#1}%
\maketitle
\begin{center}
    \centering
    \includegraphics[width=1\textwidth]{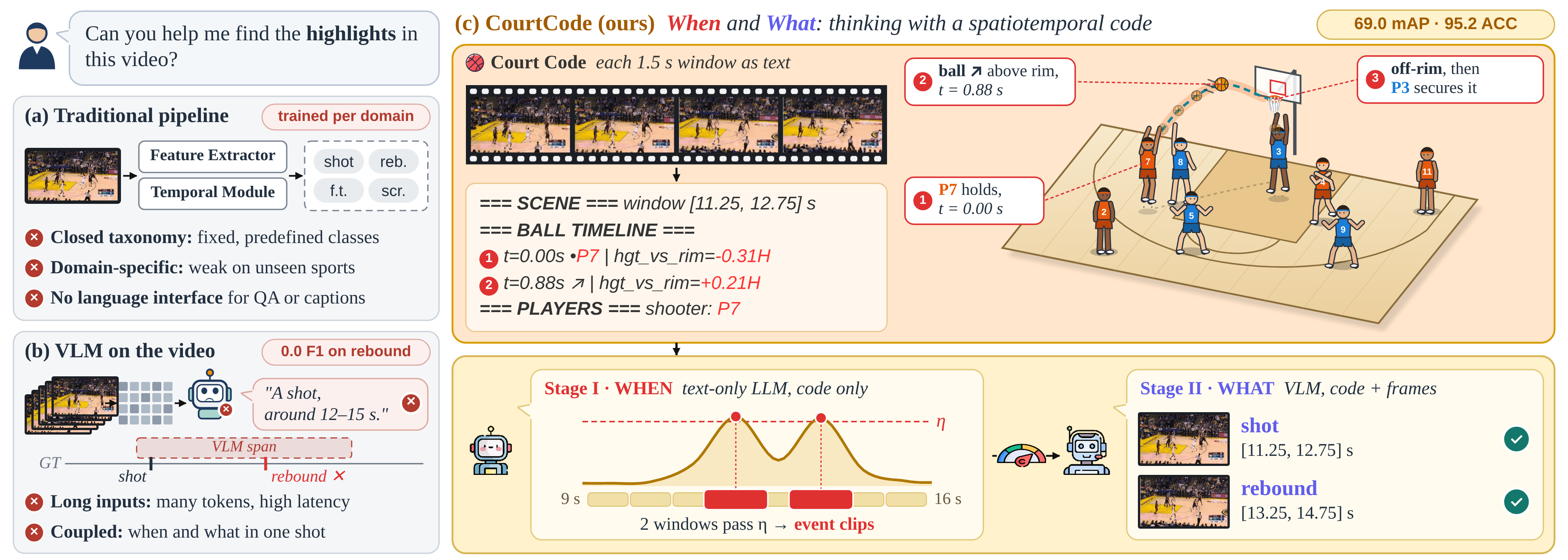}
  \captionof{figure}{\textbf{Three ways to find the highlights in a basketball broadcast.}
  (a) Traditional pipelines are trained per domain over fixed categories.
  (b) A VLM on raw video answers \emph{when} and \emph{what} at once (G2), returning one coarse span and missing the rebound.
  (c) CourtCode compiles each window into a spatiotemporal code (G1). Stage~I scores windows from the code alone, and Stage~II labels the detected clips from code and frames
  (G3).}
    \label{fig:teaser}
\end{center}
}]
\begin{abstract}
Understanding an untrimmed basketball broadcast means answering, for every event, \emph{when} it happens and \emph{what} it is. Existing approaches remain limited. Traditional sports pipelines are domain-specific and closed-taxonomy, while vision--language models (VLMs) struggle with multi-player geometry and long inputs. Recent ``spatial code'' approaches capture static frames but omit event dynamics and temporal boundaries. We propose CourtCode, which reasons over a \emph{spatiotemporal code} compiled by a training-free pipeline of off-the-shelf perception models. The code converts ball motion, rim interactions, and possession changes into temporal evidence for event detection. A cascaded reasoner separates \emph{when} from \emph{what}: a text-only, class-agnostic detector first scores temporal windows, preventing recognition errors from shifting event boundaries; detected windows are then classified through in-context symbolic--visual fusion of the code and sampled frames. With frozen perception and pixel-free dense localization, CourtCode outperforms frames-only baselines trained on the same backbone and zero-shot VLMs in both detection and classification on MultiSports basketball, and end to end it surpasses a single-score coupled model by 17.8--23.7 class-aware mAP. On the larger BasketEvent benchmark (nine classes, 33 unseen games), the code improves recognition over frames only by 2.7 mAP, about twice the gain of a generic per-frame code.
\end{abstract}    
\section{Introduction}
\label{sec:intro}

Vision language models (VLMs) have advanced rapidly, achieving strong performance on broad image and video understanding~\cite{videomme,qwen3vl,llavaonevision,gemini15}. Beyond static visual comprehension, they are increasingly applied to motion-centric tasks, such as object grounding and tracking~\cite{sam2,groundingdino}, spatial trajectory reasoning~\cite{spatialvlm,thinkinginspace}, and long-form activity analysis~\cite{timechat,vtimellm}. Sports broadcast analysis represents a natural frontier for these capabilities, as it requires models to jointly perceive fast-paced actions, track multiple interacting entities, reason over evolving spatial configurations, and interpret events across extended temporal contexts~\cite{sportsmot,sportshhi}.

Traditional pipelines (Figure~\ref{fig:teaser}a) usually combine a domain-specific feature extractor with a temporal module. These methods perform well on the tasks and domains for which they are trained, such as action spotting in soccer~\cite{soccernet2018,e2espot,tdeed} and spatio-temporal action detection across multiple sports~\cite{multisports,finesports}. However, they often generalize poorly to unseen sports or datasets. Moreover, they are restricted to a fixed set of predefined action categories and lack a natural-language interface for flexible user interaction.
In contrast, VLMs (Figure~\ref{fig:teaser}b) provide flexible natural-language interaction but face different limitations. Spatial reasoning remains a major bottleneck that linguistic prompting alone cannot resolve~\cite{thinkinginspace}; substantial improvements have so far required large-scale, spatially supervised training~\cite{spatialvlm}. Processing long and untrimmed sports broadcasts generates a large volume of visual tokens, inducing severe computational overhead and inference latency~\cite{videomme,longvu,storm}. Meanwhile, VLMs often yield only coarse temporal localization of actions and events~\cite{vtimellm,timechat}. Consequently, their reasoning becomes less reliable as video length and scene complexity increase.

Specifically, basketball event understanding is especially challenging because it requires fine-grained recognition and precise temporal localization within long, untrimmed broadcasts. A model must identify both {\bf \emph{when}} each event occurs and {\bf \emph{what}} happens. However, existing approaches still fall short of meeting these requirements, leaving three key gaps:
\textbf{(G1) A temporal--continuity gap.} Basketball events unfold across multiple frames, but existing symbolic representations~\cite{thinkingspatialcode}, text that names objects and their measured relations, do not capture this motion efficiently. Dense frame sampling creates too many visual tokens~\cite{longvu}, while frame-level spatial features encode only isolated moments. As a result, models struggle to track trajectories and precisely determine when an event begins and ends.
\textbf{(G2) A localization--recognition dependency gap.} Existing paradigms tightly couple temporal localization with fine-grained recognition~\cite{uglf,soccerclip} and prompt VLMs to answer \emph{when} and \emph{what} in one shot~\cite{vtimellm}. This coupling makes precise event timing difficult: one score must answer two questions, so a window with an obvious event but an ambiguous class scores low and drifts toward whichever class wins.
\textbf{(G3) A visual--symbolic fusion gap.} Visual frames capture player and object appearance, while symbolic representations encode spatial and temporal relationships. Neither is sufficient alone, and existing methods lack an effective way to combine these two sources of information for fine-grained event recognition~\cite{spatialvlm,tacticexpert}.

We propose \textbf{CourtCode}, a framework with a dedicated component targeting each gap.
For G1, CourtCode introduces a \emph{spatiotemporal code} as a structured textual representations generated by a training-free pipeline of off-the-shelf perception models. By organizing observations into temporally ordered sections such as ball trajectories, post-rim outcomes, and possession changes, the code transforms isolated frame-level geometry into coherent motion patterns and event windows.
For G2, we design a \emph{cascaded two-stage reasoner} that separates temporal localization from event recognition. Specifically, a class-agnostic, text-based detector first identifies \emph{when} an event occurs, after which a classifier determines \emph{what} happened only within the detected window. This separation prevents recognition errors from shifting event boundaries.
For G3, CourtCode performs \emph{in-context symbolic--visual fusion} by jointly providing the spatiotemporal code and video frames to a fine-tuned VLM within a single input sequence, without requiring a separate fusion architecture. The dense localization stage operates entirely on text input. In this work, \emph{when} covers all annotated event types, whereas fine-grained \emph{what} recognition covers four on-ball offensive classes on MultiSports and nine classes, including defensive events, on BasketEvent.

We evaluate CourtCode on the MultiSports basketball benchmark~\cite{multisports} and the larger BasketEvent benchmark~\cite{basketevent}. Temporal event detection is measured using SoccerNet-style Average-mAP~\cite{soccernet2024}, while fine-grained event recognition is evaluated as clip classification. We compare against trained temporal localizers, video classifiers, frames-only models trained on the same backbone, and zero-shot VLMs. The results validate the efficacy of all three components. First, the spatiotemporal code provides the key representation: removing its temporal structure substantially degrades both detection and recognition, the code alone, without visual frames, already outperforms zero-shot VLMs in classification, and on BasketEvent, an event-level code helps about twice as much as a generic per-frame code.
Second, separating \emph{when} from \emph{what} outperforms a single-score coupled model by 17.8--23.7 class-aware mAP end to end and achieves the best performance among trained baselines at the strictest temporal tolerance, where closely spaced events must be distinguished. Finally, in-context symbolic--visual fusion outperforms either modality alone and exceeds trained video classifiers, while using training-free perception and a pixel-free dense localization stage.

Our main contributions are summarized as follows:
\begin{itemize}\itemsep0pt
\item We introduce a compact spatiotemporal code that represents ball trajectories, rim interactions, and possession changes for event localization and recognition.
\item We develop a cascaded reasoner whose first stage is a pixel-free, class-agnostic \emph{when} detector over the code, separating localization from fine-grained \emph{what} recognition and preventing classification errors from shifting event boundaries.
\item We propose an in-context symbolic--visual fusion strategy that jointly conditions a fine-tuned VLM on the code and sampled frames, combining spatial, temporal, and appearance cues without an additional fusion module.
\end{itemize}
\section{Related Work}
\label{sec:related}

\begin{figure*}[t]\centering
  \includegraphics[width=1\textwidth]{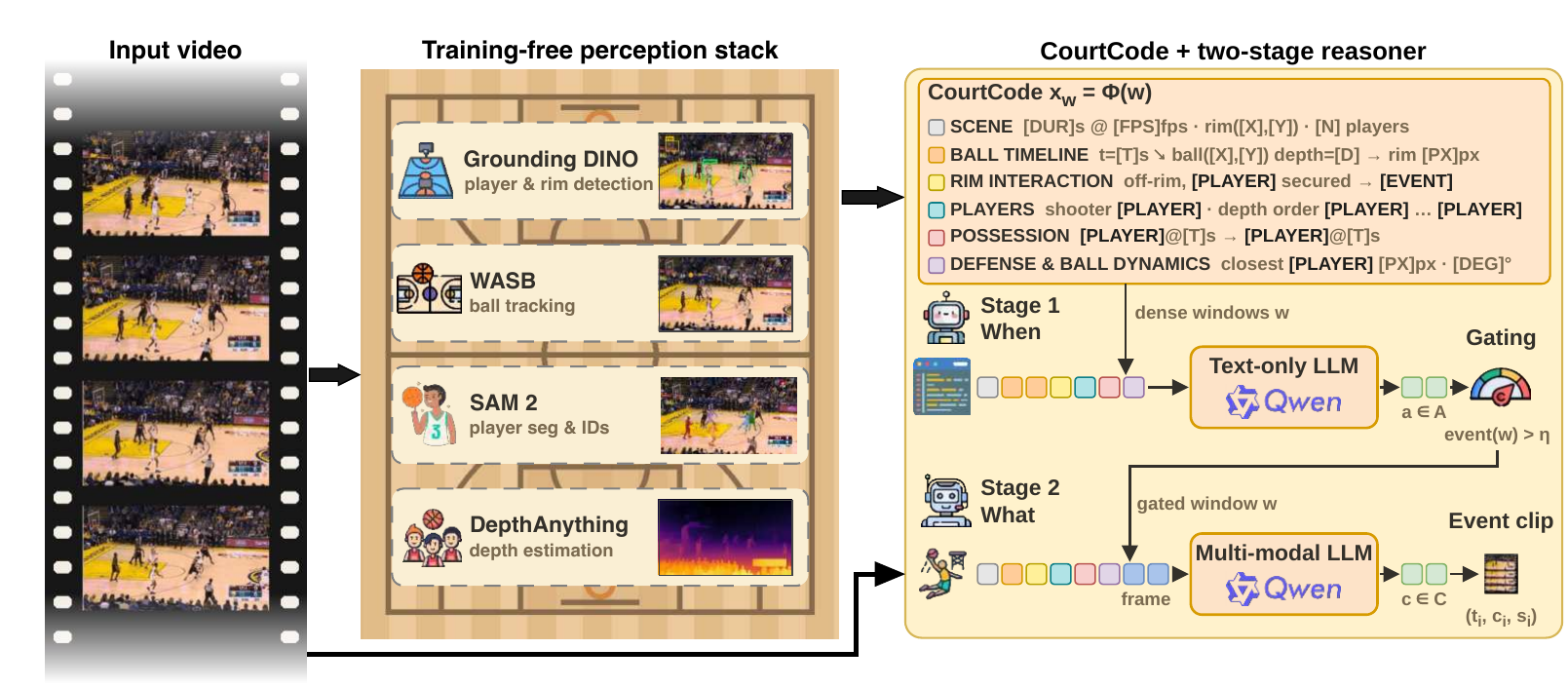}
  \caption{The CourtCode pipeline. A training-free perception stack feeds the
  compiler $\Phi$, which turns each window $w$ into its code $x_w=\Phi(w)$. 
  Token colors mark code sections, and blue tokens represent frames. Stage~1 scores $x_w$ alone for the class-agnostic \emph{when} score $\mathrm{event}(w)$. Stage~2 reads $x_w$ plus sampled frames for \emph{what}, giving events $(t_i, c_i, s_i)$, on windows with $\mathrm{event}(w)>\eta$ only.}
\label{fig:pipeline}
\end{figure*}

\subsection{Sports-Video Analysis}

Specialized sports-analysis pipelines typically combine domain-specific visual features with temporal modeling modules~\cite{sportssurvey,teamsportshar}. A central task is action spotting, which localizes sparse events in long, untrimmed broadcasts~\cite{spottingsurvey}. SoccerNet introduced this setting and the Average-mAP metric based on a temporal tolerance $\delta$~\cite{soccernet2018}, and its annual challenges continue to drive progress~\cite{soccernet2024}. Representative methods include end-to-end spotting models~\cite{e2espot}, architectures designed to improve temporal discriminability~\cite{tdeed}, and approaches that address long-range dependencies and class imbalance for precise event localization~\cite{pes}. Spatio-temporal action detection extends event localization to individual players, identifying and tracking their actions over time on densely annotated sports datasets~\cite{multisports,finesports}. On MultiSports, track-aware feature aggregation has achieved strong tube-detection performance under large actor and camera motion~\cite{largemotion}, supported by sports-specific multi-object tracking methods~\cite{sportsmot}. Concurrent work grounds events to responsible players using trajectory-guided models trained on 45k in-domain annotations~\cite{basketevent}. However, these systems remain limited by poor generalization, coupled localization and recognition, and the absence of a natural-language interface. 

On the other side, VLMs~\cite{qwen25vl,qwen3vl,llavaonevision,gemini15} provide a natural-language interface and strong clip-level video understanding~\cite{videomme}. However, they still face two major limitations: weak visual-spatial reasoning that often requires dedicated spatial supervision~\cite{thinkinginspace,spatialvlm}, and inefficient processing of long videos with only coarse temporal localization~\cite{longvu,storm,vtimellm,timechat}. These limitations become especially severe in long-form sports broadcasts~\cite{sportstime}. CourtCode avoids these limitations by removing the VLM from dense long-video processing. Temporal detection is performed entirely over text, while the VLM analyzes only short detected clips using the spatiotemporal code for grounding. By further separating class-agnostic localization from event recognition, CourtCode improves efficiency without allowing recognition errors to affect event timing.

\subsection{Structured Perception-to-Text Grounding}

Our work builds on approaches that convert visual perception into explicit symbolic representations for language-model reasoning. For example, Thinking with spatial code~\cite{thinkingspatialcode} represents video using structured spatial variables, such as 3D bounding boxes and semantic labels, enabling a large language model (LLM) to reason directly over scene geometry. LocateAnything3D~\cite{locateanything3d} similarly introduces a Chain-of-Sight process that generates 2D evidence before making 3D predictions. Unlike training-based approaches such as SpatialVLM~\cite{spatialvlm}, these methods construct explicit symbolic states at inference time, making them model-agnostic. However, they primarily address static or frame-level 3D question answering in generic scenes rather than temporally evolving sports events.

Recent methods similarly decouple perception from reasoning using textual evidence units or structured summaries~\cite{dpl,coe}. Zero-shot approaches further incorporate temporal cues through LLM-generated sub-action descriptions aligned with video frames~\cite{actalign} or through spatiotemporal prompting~\cite{stprompting}. However, these representations remain generic and do not explicitly model multi-player geometry over time. Existing symbolic codes are largely limited to frame-level snapshots, describing \emph{where} objects are without reliably capturing \emph{when} an event occurs. In contrast, our \emph{spatiotemporal code} explicitly captures motion across event windows through ball trajectories, rim-relative position, post-rim interactions, possession changes, and defensive proximity. This temporal structure enables event detection directly from the code rather than limiting symbolic reasoning to frame-level tasks.
\section{Method}
\label{sec:method}

\subsection{Problem Formulation}

Given an untrimmed basketball broadcast, our goal is to predict structured \emph{when--what} event tuples. Formally, for an input video $V=\{I_1,\ldots,I_T\}$ containing $T$ frames, the system outputs an event set $E=\{t_i,c_i,s_i\}_{i=1}^{N}$. Here, $N$ denotes the total number of annotated events in $V$, $t_i$ denotes the timestamp of the $i$-th event, and $c_i \in \mathcal{C}$ and $\mathcal{C} = \{\text{shot},\text{free throw},\text{rebound},\text{screen}\}$ represents the fine-grained event classes. $s_i$ is a confidence score used to rank predictions during detection inference. Unlike clip-level classification, which assumes one event per trimmed clip, our setting requires the model to determine both how many events occur and when they occur in an untrimmed video.

\subsection{Overview of CourtCode}

Figure~\ref{fig:pipeline} illustrates the CourtCode pipeline, which consists of three main components for generating structured \emph{when--what} event tuples. First, a training-free perception stack extracts player, ball, rim, and depth information from each window. A compiler $\Phi$ then transforms these measurements into the \emph{CourtCode} as: $x_w=\Phi(w)$, a structured textual representation of the event’s temporal dynamics. Finally, a two-stage reasoning agent first determines \emph{when} an event occurs using a class-agnostic detector, and then identifies \emph{what} happened using a positives-only classifier on the detected windows. Thus, visual frames are used only for fine-grained recognition and never enter the dense detection stage.


\subsection{Perception Layer}

The perception requirements follow directly from the structure of a basketball event. The ball must be tracked through rapid small-object motion, the rim must be localized to determine whether the ball approaches or leaves the rim plane, and player identities must remain consistent as possession changes and the camera moves. Because broadcast footage varies widely in viewpoint, court appearance, and calibration, each measurement must be obtained without in-domain training. We therefore use four off-the-shelf components, none trained or tuned on our dataset: Grounding DINO~\cite{groundingdino} detects players, the rim, and the backboard across different court settings; WASB~\cite{wasb,tracknet} tracks the small and fast-moving ball; SAM~2~\cite{sam2} maintains player identities across camera motion; and Depth Anything V2~\cite{depthanythingv2} estimates relative depth for rim-plane reasoning. Each output feeds a section of the CourtCode, including player tracks, ball trajectories, rim location, and depth cues. Therefore, the perception pipeline is designed specifically to make the code's temporal-spatial evidence measurable.

\subsection{CourtCode}

The reasoner requires a representation that provides explicit
multi-object spatial grounding, preserves the temporal evidence that
defines an event, and remains compact enough for efficient VLM processing.
Each code $x_w$ carries six sections: \textsc{Scene}, \textsc{Ball
Timeline}, \textsc{Rim Interaction}, \textsc{Players}, \textsc{Possession},
and \textsc{Defense \& Ball Dynamics}. Together, they meet these requirements
along two axes.

\begin{figure}[t]\centering
  \includegraphics[width=\linewidth]{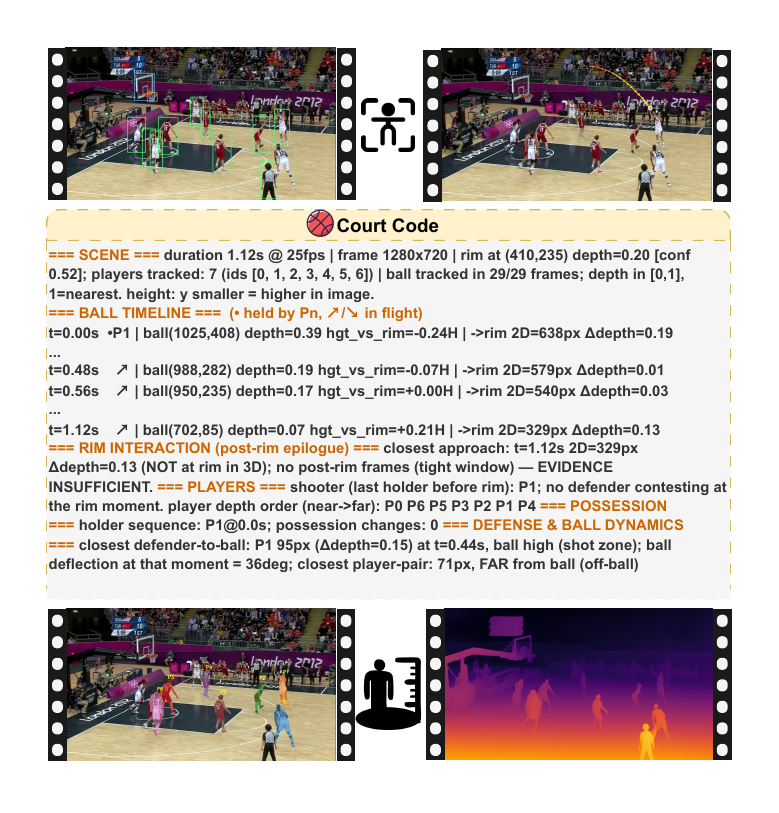}
  \caption{A real \emph{CourtCode} excerpt---the input to the reasoner. The time-ordered \textsc{Ball Timeline}, the \textsc{Rim
  Interaction} epilogue, and \textsc{Possession}/\textsc{Defense} reversals
  let the reasoner recover a \emph{screen} despite ambiguous per-frame priors.}
  \label{fig:courtcode}
\end{figure}

\textbf{Spatially}, the code anchors each object to the court geometry. The \textsc{Scene} section defines the global context, including rim position and depth, frame dimensions, and the numbers of detected players and balls. Each \textsc{Ball Timeline} entry records the ball's 2D position, depth, rim-relative height, and 2D/3D distance to the rim. The \textsc{Players} section orders players by depth, while \textsc{Defense \& Ball Dynamics} captures the nearest-defender distance and spatial relationships among off-ball players. In the example shown in Figure~\ref{fig:courtcode}, these cues allow the reasoner to determine that the closest player pair is 71 px apart and far from the ball, providing explicit multi-player geometry that VLMs often infer unreliably from pixels alone.

\textbf{Temporally}, the code represents sequences rather than isolated snapshots. The \textsc{Ball Timeline} orders observations over time and marks possession state, airborne motion, and vertical direction, allowing the reasoner to follow a trajectory $t_1{\to}t_2{\to}\dots$. In Figure~\ref{fig:courtcode}, for example, the ball rises from below the rim at $t{=}0.48$ s to above it at $t{=}1.12$ s. The \textsc{Rim Interaction} section summarizes what happens after the ball approaches the rim, distinguishing downward motion through the rim plane from a deflection followed by possession. The \textsc{Possession} section tracks changes in the ball holder, while \textsc{Defense \& Ball Dynamics} records direction reversals. Each code also includes weak candidate-event priors that the reasoner may override. In Figure~\ref{fig:courtcode}, the frame-level priors are ambiguous, but the off-ball player pair and possession sequence together reveal a \emph{screen}.


\subsection{Two-stage Reasoning}

The LLM processes the code much like a scout reviews a game log: it first scans the full sequence to identify \emph{when} events occur, then revisits only the detected moments to determine \emph{what} happened. The first stage (s1) is lightweight and class-agnostic, while the second stage (s2) performs more detailed reasoning and can incorporate visual evidence from the corresponding video clips.

The first stage is a class-agnostic detection pass. Because jointly predicting event timing and fine-grained labels can propagate recognition errors into localization, this stage estimates only whether an event has occurred. For each dense window $w$, a text-only LLM takes the corresponding code $x_w$ as input and scores the four event classes against a fifth candidate, \textsc{no event}, that stands for routine play:
$\mathcal{A}=\mathcal{C}\cup\{\textsc{no event}\}$. Rather than generating
a label freely, the model writes each candidate $a$ as a fixed answer string
of $K_a$ tokens $y^{a}_{1:K_a}$ and evaluates it, using teacher-forced likelihood, and normalizes the resulting scores with a
softmax:
\begin{equation}
\begin{aligned}
&\ell_a(w) = \sum_{k=1}^{K_a} \log p_{\textsc{s1}}\!\left(y^{a}_{k} \mid x_w, y^{a}_{<k}\right), \\
&P_{\textsc{s1}}(a \mid x_w) = \frac{\exp \ell_a(w)}{\sum_{a' \in \mathcal{A}} \exp \ell_{a'}(w)}.
\end{aligned}
\label{eq:tf}
\end{equation}
The event score then collapses every event class into a single
event-versus-routine decision:
\begin{equation}
\mathrm{event}(w) = 1 - P_{\textsc{s1}}(\textsc{no\_event} \mid x_w).
\label{eq:eventness}
\end{equation}
and each window contributes one prediction at its center, yielding a
per-window event score along the video. This separates temporal
localization from the more difficult task of assigning a fine-grained
class at the event boundary. Meanwhile, teacher-forced scoring produces
stable and deterministic candidate scores using one forward pass per
candidate. We call this stage \emph{class-agnostic} because the class
probabilities are marginalized into a single event score, and only
$\mathrm{event}(w)$ leaves this stage. This design can also detect
events outside the s2 label space: defensive steals and blocks are
absent from $\mathcal{C}$, yet their windows may still reduce
$P_{\textsc{s1}}(\textsc{no\_event}\mid x_w)$ and receive high event
scores.



The second stage is applied only to windows selected by s1. Because each input window is already predicted to contain an event, s2 performs \emph{positives-only} classification over the four classes in $\mathcal{C}$, without a $\textsc{no\_event}$ option. Using the same teacher-forced scoring as Equation~\eqref{eq:tf}, it produces a class posterior $P_{\textsc{s2}}(c\mid\cdot)$, whose argmax determines the event label. The classification confidence is then combined with the s1 detection score to form the final prediction.

\begin{table*}[t]\centering\footnotesize
\setlength{\tabcolsep}{3.6pt}\renewcommand{\arraystretch}{0.92}
\caption{\textbf{Main results.} MultiSports: class-agnostic spotting (\emph{when}; 81 events)
and 4-class clip classification (\emph{what}; 83 clips). BasketEvent: 9-class multi-label
\emph{what} on 3,961 clips from 33 unseen games. Zero-shot VLMs see frames only.
\textbf{Bold}/\underline{underline}: best/second. BasketEvent uses only our own perception. F$_1$ and exact use per-class thresholds chosen on training clips.}
\label{tab:main}
\begin{tabular}{l cccc cccccc ccc}
\toprule
 & \multicolumn{4}{>{\columncolor{hdA}}c}{MultiSports Stage-1 (\emph{when})}
 & \multicolumn{6}{>{\columncolor{hdB}}c}{MultiSports Stage-2 (\emph{what}, 4-class)}
 & \multicolumn{3}{>{\columncolor{hdC}}c}{BasketEvent (\emph{what})} \\
\cmidrule(lr){2-4}\cmidrule(lr){6-9}\cmidrule(lr){10-11}\cmidrule(lr){12-14}
 & \multicolumn{3}{c}{Avg-mAP $\uparrow$} & & \multicolumn{4}{c}{per-class F1 $\uparrow$} & \multicolumn{2}{c}{overall $\uparrow$} & \multicolumn{3}{c}{overall $\uparrow$} \\
Method & $\delta1$ & $\delta3$ & $\delta5$ & rec@.5 & shot & f.t. & reb. & scr. & ACC & mF$_1$ & mAP & mF$_1$ & exact \\
\midrule
\grp{Trained in-domain}
ActionFormer     & 56.8 & 71.3 & 74.1 & \na & \na & \na & \na & \na & \na & \na & \na & \na & \na \\
TriDet           & 58.9 & 65.9 & 68.0 & \na & \na & \na & \na & \na & \na & \na & \na & \na & \na \\
SlowFast         & \sbest{65.7} & \sbest{80.9} & \textbf{84.4} & \sbest{92.6} & \sbest{92.9} & \textbf{100} & \sbest{92.6} & \sbest{81.8} & \sbest{91.6} & \sbest{91.8} & \na & \na & \na \\
VideoMAE         & \na & \na & \na & \na & \sbest{92.9} & \textbf{100} & 88.9 & \sbest{81.8} & 90.4 & 90.9 & \na & \na & \na \\
\grp{Zero-shot VLM (frames only)}
Qwen2.5-VL-7B & 43.2 & 66.8 & 71.3 & 79.0 & 50.7 & 0.0 & 0.0 & 27.7 & 32.5 & 19.6 & 20.6 & 27.6 & 0.8 \\
Qwen3-VL-8B & 50.6 & 76.5 & 79.9 & 85.2 & 66.7 & 0.0 & 0.0 & 28.6 & 48.2 & 23.8 &  26.2 & 30.1 & 3.2 \\
InternVL3-8B & 56.5 & 75.7 & 78.9 & 86.4 & 69.3 & 0.0 & 0.0 & 0.0 & 53.0 & 17.3 & 18.6 & 27.9 & 0.7 \\
InternVL3.5-8B & 55.1 & 74.8 & 78.5 & 86.4 & 69.0 & 0.0 & 0.0 & 22.2 & 53.0 & 22.8 & 20.2 & 25.8 & 0.6 \\
Gemma-4-12B & 49.6 & 70.2 & 74.8 & 81.5 & 61.5 & 0.0 & 0.0 & 22.2 & 43.4 & 20.9 & 22.3 & 7.2 & 5.2 \\
GLM-4.6V-Flash & 51.7 & 72.4 & 76.0 & 84.0 & 65.5 & 0.0 & 0.0 & 26.7 & 47.0 & 23.1 & 27.5 & 32.7 & 2.9 \\
Qwen3.5-9B {\scriptsize\textcolor{gray}{(our base)}} & 55.8 & 76.3 & 79.6 & 87.7 & 71.4 & 25.0 & 20.0 & 33.3 & 54.2 & 37.4 & 31.6 & 37.1 & 3.3 \\
\grp{CourtCode (ours) and ablations}
Text-only (no pixels) & \na & \na & \na & \na & 89.9 & \sbest{66.7} & 73.1 & 54.7 & 81.9 & 71.1 & 38.8 & 41.6 & 18.8 \\
Frames-only (no code) & 48.7 & 69.5 & 74.2 & 82.7 & 76.1 & \textbf{100} & 47.4 & 60.0 & 67.5 & 70.9 & \sbest{53.8} & \sbest{57.4} & \sbest{31.2} \\
\rowcolor{oursbg}
\textbf{CourtCode} (ours) & \textbf{69.0} & \textbf{81.4} & \sbest{84.2} & \textbf{97.5} & \textbf{96.6} & \textbf{100} & \textbf{94.1} & \textbf{90.9} & \textbf{95.2} & \textbf{95.4} & \textbf{56.5} & \textbf{60.8} & \textbf{38.6} \\

\bottomrule
\end{tabular}
\end{table*}

\subsection{In-context Fusion}

We compare two regimes for the second-stage posterior on the same detected windows. In the \textbf{text-only} setting, a fine-tuned LLM predicts the event class from the CourtCode alone: $P_{\textsc{s2}}(c\mid x_w)$. In the \textbf{VLM-grounded} setting, a fine-tuned VLM jointly processes the CourtCode and sampled video frames: $P_{\textsc{s2}}(c\mid x_w,w)$. Fusion is performed entirely in context: the symbolic code and visual frames are represented as tokens within a single input sequence, requiring no additional fusion module. The gap between the two rows is exactly what the frames add on top of the
code: appearance cues for visually distinctive classes, where geometry
alone underdetermines the label.


\subsection{From Scores to Event Outputs}

The two stages are combined multiplicatively to obtain the final class-specific score for each window: $s(w,c)=\mathrm{event}(w)\cdot P_{\textsc{s2}}(c\mid x_w,w)$. The predicted label is $c^{\star}=\arg\max_{c\in\mathcal{C}}s(w,c)$, so a class receives a high score only when Stage~1 predicts that the window contains an event and Stage~2 assigns that class a high posterior. During inference, the system scans the video with dense windows, compiles the CourtCode for each window, and computes the event score. Stage~2 is applied only to windows whose event scores exceed a deployment threshold $\eta$. Each prediction is emitted at the center of its window as $\bigl(\mathrm{center}(w),c^{\star},s(w,c^{\star})\bigr)$. For evaluation, we use the unthresholded score sequence. We report results without temporal non-maximum suppression (NMS) as the primary setting and use temporal NMS only as an additional high-precision operating point. The threshold $\eta$ therefore affects deployment only, not any reported metric.
\section{Experiments}
\label{sec:exp}

  \paragraph{Dataset.}
  We evaluate on the basketball subset of MultiSports~\cite{multisports}, untrimmed broadcast videos with per-instance temporal annotations. Its test set contains 12 videos, 81
  ground-truth events and 319 densely sampled candidate windows; fine-grained recognition uses 83 in-scope test clips over four on-ball offensive classes, with 484 clips for
  training. To test scale, we add BasketEvent~\cite{basketevent}: 3,961 test clips from 33 games unseen in training, with nine multi-label event classes. Construction details
  are in Appendix~B.

  \paragraph{Implementation.}
  We use Qwen3.5-9B as the text reasoner and Qwen3-VL-8B-Instruct as the VLM; on BasketEvent, Qwen3.5-9B also serves as the VLM. All reasoners are adapted with 4-bit QLoRA on
  each dataset's training split only, while all perception components remain frozen and are neither trained nor tuned on either dataset. Stage~1 scans each video with a stride
  of 1.5\,s. Checkpoints, window and perception configurations, QLoRA hyperparameters and prompts are in Appendices~A--B. The deployment threshold $\eta{=}0.9$ does not affect any reported result, as shown in Appendix~C.

  \paragraph{Tasks and Evaluation Metrics.}
  Temporal event detection (\emph{when}) measures how accurately events are localized: a prediction is correct when it falls within a tolerance $\delta$ of a ground-truth
  event~\cite{soccernet2024}. We report Average-mAP for $\delta{=}1\text{--}5$\,s and recall@0.5 over all 319 dense predictions without suppression. Fine-grained recognition
  (\emph{what}) is four-way clip classification over $\mathcal{C}$ on MultiSports, scored by accuracy and macro-F1. On BasketEvent it is multi-label, scored by mAP, macro-F1
  and exact match, with per-class thresholds chosen on training clips. Protocol details are in Appendix~C.

  \paragraph{Baselines.}
  Because MultiSports targets tube detection rather than our event-detection protocol~\cite{nsva}, we adapt representative baselines using their official implementations. All
  are trained on the same split without test-set tuning, and their outputs are converted to center-time predictions under the same no-suppression setting (Appendix~C). For
  \emph{when}, we compare against ActionFormer~\cite{actionformer}, TriDet~\cite{tridet} and a SlowFast~\cite{slowfast} binary spotter; for \emph{what}, against SlowFast and
  VideoMAE~\cite{videomae}. On BasketEvent, a frames-only model trained with our recipe but without code serves as the trained baseline. We also evaluate zero-shot VLMs on
  frames: InternVL3-8B~\cite{internvl}, InternVL3.5-8B~\cite{internvl35}, Qwen2.5-VL-7B~\cite{qwen25vl}, Qwen3-VL-8B~\cite{qwen3vl}, Qwen3.5-9B~\cite{qwen35},
  Gemma-4-12B~\cite{gemma4} and GLM-4.6V-Flash~\cite{glm46v}.

\begin{figure}[t]\centering
  \includegraphics[width=1\linewidth]{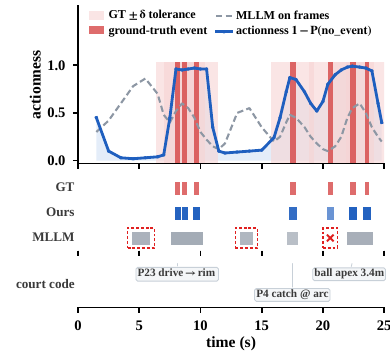}
  \caption{\textbf{Stage-1 detection on one test video.} The actionness
  $1-P(\textsc{no event})$ is computed from the CourtCode alone and rises only
  on ground-truth events (red, shaded to the $\delta$ tolerance). Tracks: ours
  at @0.5 vs.\ a zero-shot VLM, dashed boxes marking errors; bottom: the
  compiled code.}
  \label{fig:timeline}
\end{figure}
\section{Results and Discussions}
\subsection{Main Results}
\label{sec:main}

\paragraph{Temporal event detection (\emph{when}).}
Decoupling localization from classification is the key design choice. As Tab.~\ref{tab:main} shows, the class-agnostic detector reaches 69.0 Average-mAP at $\delta{=}1$\,s, ahead of the trained SlowFast spotter (65.7) and ActionFormer (56.8). This strictest tolerance matters most in basketball, where a shot and its rebound may be only seconds apart. At $\delta{=}5$\,s it reaches 84.2 Average-mAP, 0.2 below SlowFast, and 97.5\% recall, the highest of all rows. It improves on coupled spotting by 26--31 points at every tolerance. Fig.~\ref{fig:timeline} plots the event score over a test video: it rises only near ground-truth events and stays low during routine play. All rows are scored on this full sequence of 319 predictions without suppression, so the gain does not come from choosing a high-recall threshold. CourtCode thus matches a trained pixel spotter without in-domain perception training and without frames during dense detection. With the same backbone and recipe, a frames-only detector reaches only 48.7 at $\delta{=}1$\,s and 82.7\% recall, so the gain comes from the code rather than from fine-tuning. Zero-shot VLMs process frames densely yet reach only 43.2--56.5 at $\delta{=}1$\,s and at most 87.7\% recall.

\begin{figure}[t]\centering
\includegraphics[width=\linewidth]{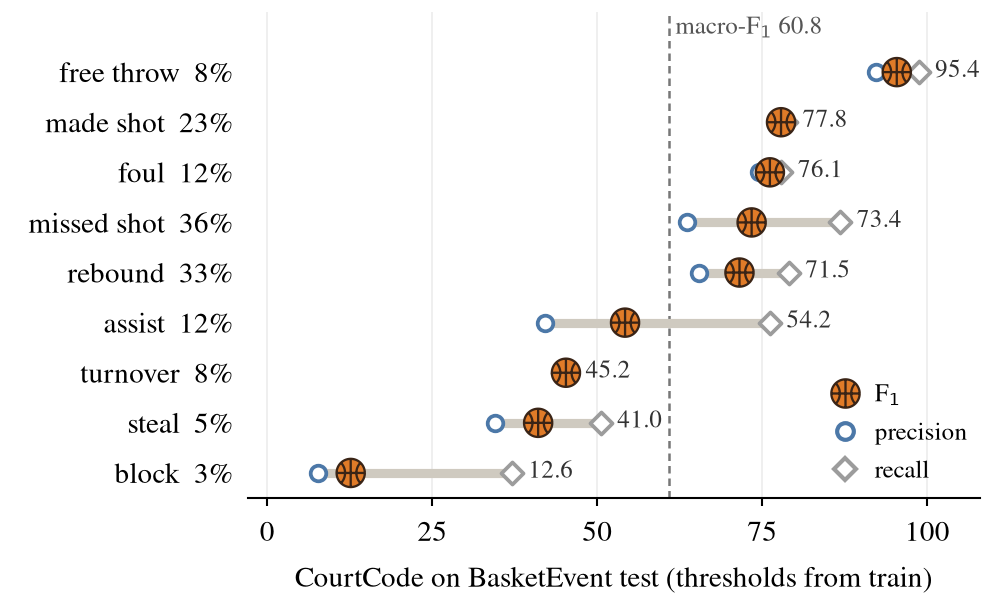}
\caption{\textbf{CourtCode per-class F$_1$ on BasketEvent} (threshold 0.5), with
precision and recall. Percentages give each class's share of test clips. Dashed line represents the macro-F$_1$.}
\label{fig:be_classes}
\end{figure}

\paragraph{Fine-grained event recognition (\emph{what}).}
On MultiSports, the code alone already reaches 81.9\% accuracy and 71.1 macro-F$_1$. Zero-shot VLMs collapse toward the majority class: apart from our base model Qwen3.5-9B, none recognizes a single free throw or rebound, and macro-F$_1$ stays at or below 37.4. Adding frames raises accuracy to 95.2\% and gives the best score on every class, on par with the trained video classifiers. The gain over frames only is largest on the temporally defined screen and rebound ($+30.9$ and $+46.7$ F$_1$). BasketEvent tests whether this holds on a larger, harder benchmark, with only our own perception. With the same recipe, frames\,+\,code improves on frames only by $+2.7$ mAP, $+3.4$ macro-F$_1$ and $+7.4$ exact match. All zero-shot VLMs stay between 20.2 and 31.6 mAP, including our own base model, so the task needs adaptation and is not solved by scale alone. Fig.~\ref{fig:be_classes} breaks the result down by class. CourtCode reaches 95.4 F$_1$ on free throw and above 71 on made shot, foul, missed shot and rebound, the events with a clear ball--rim or stoppage signature. Events defined by possession changes are harder: assist reaches 54.2, turnover 45.2 and steal 41.0. Block, the rarest class (3\% of clips), remains the hardest at 12.6 F$_1$.

\begin{figure*}[t]
    \centering
    \includegraphics[width=0.89\linewidth]{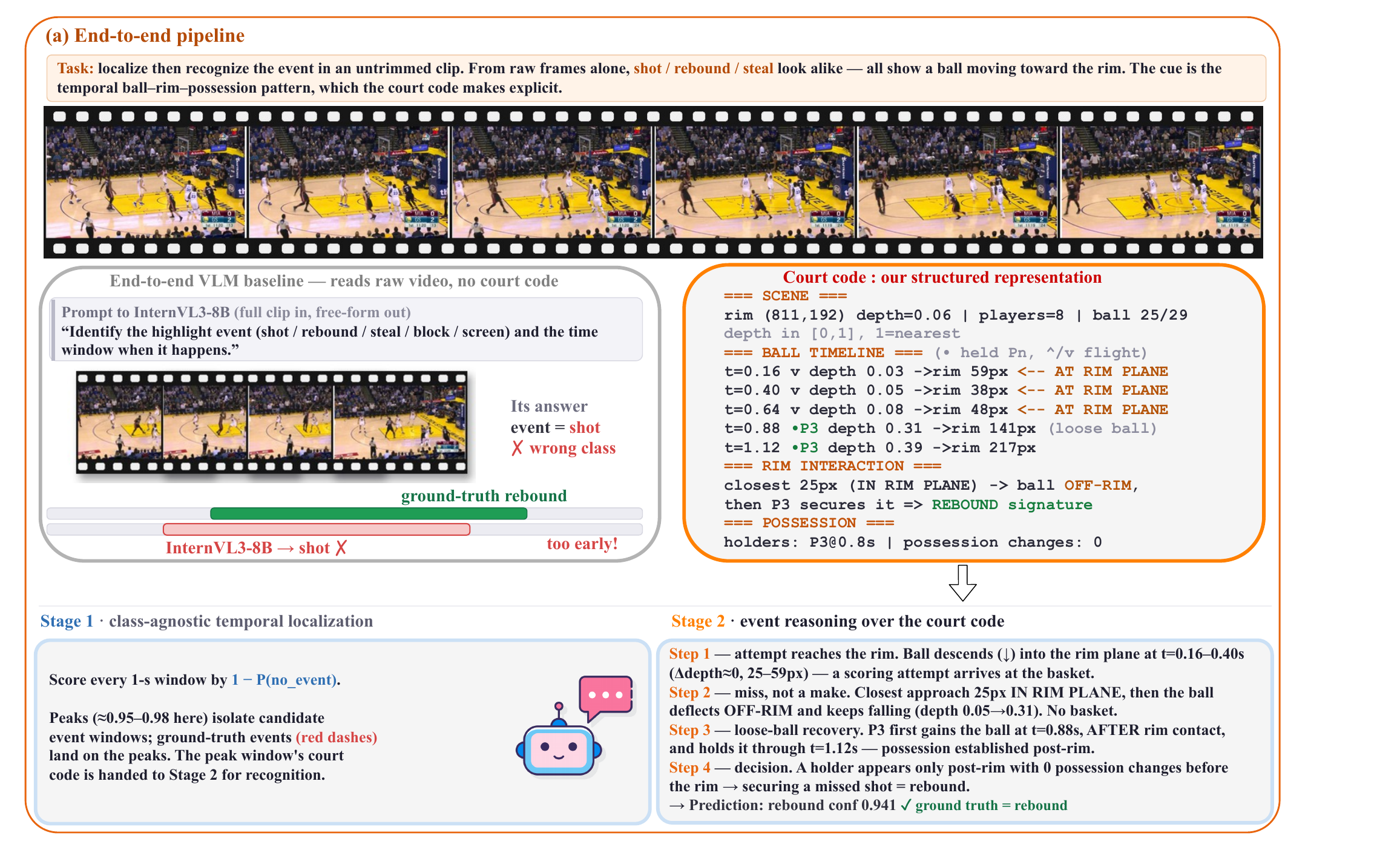}
    \caption{\textbf{Case study on a contested rebound.} The code shows
    the ball going \textsc{off-rim} with P3 securing it only post-contact;
    the cascade classifies \textbf{rebound} (conf.\ 0.941, correct), while
    an end-to-end VLM picks a too-early window and the wrong class.}
    \label{fig:case}
\end{figure*}

\subsection{Ablation Studies}
\label{sec:ablation}

Tab.~\ref{tab:ablation} tests the cascade end to end, then the structure of the code, its content, and the perception behind it. In end-to-end spotting a hit needs both time and class correct: a coupled model that answers \emph{when} and \emph{what} with one score reaches 44.3 class-aware Average-mAP at $\delta{=}1$\,s and our cascade 62.1, a gap that widens to 23.7 at $\delta{=}5$\,s (Tab.~\ref{tab:ablation}a; Appendix~E). On MultiSports, collapsing the code to a static snapshot lowers detector Average-mAP from 84.2 to 70.0 and macro-F$_1$ from 71.1 to 55.2 (Tab.~\ref{tab:ablation}b). Removing any single layer costs 0.9--1.1 detection mAP and 0.4--1.3 macro-F$_1$, while keeping only the \textsc{Ball Timeline} costs 13.1 and lowers detection to 76.9: the layers are complementary, and performance comes from spatiotemporal structure rather than spatial layout.

On BasketEvent, all rows share one backbone and recipe (Tab.~\ref{tab:ablation}c). A generic per-frame code adds 1.4 mAP over frames only; the event code, which states holders, passes, shots and rim passes, adds 2.7 and raises macro-F$_1$ from 57.4 to 60.8 and exact match from 31.2 to 38.6. Shuffling event codes across clips drops mAP to 52.9, below frames only, so the gain comes from what the code says about the clip, not from extra tokens. The model must also learn to read it: without fine-tuning, the code lowers zero-shot mAP for all six VLMs, by 1.5 to 6.7. SAM3 tracks lift mAP to 57.7 and exact match to 42.1 (Tab.~\ref{tab:ablation}d), so better tracking carries over directly to recognition.

\begin{table}[t]\centering\footnotesize
\setlength{\tabcolsep}{3.4pt}\renewcommand{\arraystretch}{0.95}
\providecommand{\hdrow}[5]{\rowcolor{#1}\textit{#2} & \textit{#3} & \textit{#4} & \textit{#5}\\}
\caption{\textbf{Ablations.} (a) MultiSports end-to-end spotting, class-aware Avg-mAP: a hit needs both time and class correct. (b) MultiSports, text-only reasoner, $\delta{=}5$\,s with light temporal NMS. (c, d) BasketEvent, Qwen3.5-9B with the same QLoRA recipe; shaded rows are the default.}
\label{tab:ablation}
\begin{tabular}{l ccc}
\toprule
\hdrow{hdB}{(a) End-to-end (MultiSports)}{$\delta{=}1$\,s}{3\,s}{5\,s}
Coupled (one model, when\,+\,what) & 44.3 & 50.8 & 53.6 \\
\rowcolor{oursbg} Cascade (ours) & \textbf{62.1} & \textbf{73.4} & \textbf{77.3} \\
\midrule
\hdrow{hdB}{(b) Temporal structure (MultiSports)}{Det.\ mAP}{mF$_1$}{ACC}
\rowcolor{oursbg} Spatiotemporal code & \textbf{84.2} & \textbf{71.1} & \textbf{81.9} \\
$-$\textsc{Rim Interaction} & 83.1 & 69.8 & 80.7 \\
$-$\textsc{Possession} & 83.1 & 70.4 & 81.3 \\
$-$\textsc{Defense} & 83.3 & 70.7 & 81.6 \\
\textsc{Ball Timeline} only & 76.9 & 58.0 & 80.7 \\
Static snapshot & 70.0 & 55.2 & 77.1 \\
\midrule
\hdrow{hdC}{(c) Content of the code (BasketEvent)}{mAP}{mF$_1$}{exact}
Frames only (no code) & 53.8 & 57.4 & 31.2 \\
\,+ generic per-frame code & 55.2 & 58.4 & \textbf{39.0} \\
\rowcolor{oursbg} \,+ event code (ours) & \textbf{56.5} & \textbf{60.8} & 38.6 \\
\,+ event code, shuffled across clips & 52.9 & 56.9 & 35.6 \\
\midrule
\hdrow{hdC}{(d) Perception (BasketEvent)}{mAP}{mF$_1$}{exact}
\rowcolor{oursbg} Own perception (ours) & 56.5 & \textbf{60.8} & 38.6 \\
SAM3 tracks (upper bound) & \textbf{57.7} & \textbf{60.8} & \textbf{42.1} \\
\bottomrule
\end{tabular}
\end{table}


\subsection{Case Study}

Fig.~\ref{fig:case} follows one test event from detection to recognition. The raw frames are ambiguous: a ball moving toward the rim may be a shot, a rebound or a steal. The Ball Timeline records the ball deflecting \textsc{off-rim}, and Possession shows P3 gaining control only after the rim contact, clear evidence of a rebound. Stage~1 localizes the event window, and Stage~2 classifies it as a rebound with confidence 0.941. A VLM reading the raw video instead selects an earlier window and predicts the wrong class.
\section{Conclusion}
\label{sec:conclusion}

We presented \emph{CourtCode}, a spatiotemporal code of basketball play with a cascaded reasoner that localizes events from the code alone and recognizes them from code and frames. On MultiSports, it outperforms frames-only models trained on the same backbone and zero-shot VLMs, and end to end the cascade beats a single-score coupled model by 17.8 class-aware mAP. On BasketEvent, an event-level code improves recognition over frames only about twice as much as a generic per-frame code. The main limitation is perception: tracking errors propagate into the code, and rare defensive events such as blocks remain hard. Extending CourtCode to full games and other sports is future work.
{
    \small
    \bibliographystyle{ieeenat_fullname}
    \bibliography{main}
}

\clearpage
\setcounter{page}{1}
\maketitlesupplementary
\appendix
\section{Prompt Templates and Candidate Verbalizations}
\label{app:prompts}

All reasoners are read out by teacher-forced candidate scoring
(Eq.~\eqref{eq:tf}): the fixed candidate string of each class is appended to
the chat-templated prompt, the log-likelihood of its tokens is summed, and the
candidates are normalized by a softmax. No free-form generation is parsed at
any point, and the chat template's reasoning mode is disabled
(\texttt{enable\_thinking=False}). The boxes below quote the strings shipped
with the code release: literal newlines are preserved, soft line wraps are
display-only, and em dashes are shown as \texttt{--}. The boxes show the
MultiSports prompts; the BasketEvent variant is described at the end of this
section.

\begin{promptbox}{Teacher-forced candidate strings}
Text stages : Final Answer: {"event_type": "<c>"}
Stage-2 VLM : {"event_type": "<c>"}
\end{promptbox}

\noindent
At fine-tuning time the supervised target is the \emph{same} string (plus
end-of-sequence), with the loss masked to the answer tokens only (prompt
positions set to $-100$) --- training and evaluation share one verbalization,
and scoring stays deterministic at one forward pass per candidate.
\noindent
The candidate strings share one template and differ only in the class-name
tokens, so candidate lengths differ by a few tokens and Eq.~\eqref{eq:tf} is
not length-normalized. This does not affect the Stage-1 detection score,
which reads only the \textsc{no\_event} candidate of fixed length; for Stage-2's class comparison, fine-tuning on the
same verbalizations calibrates the per-class scores.
\paragraph{Stage-1 class-agnostic detector (text-only).}

Stage~1 is a \emph{detector}, but its prompt deliberately reads like a
five-way choice: the named classes exist only to define the candidate set
$\mathcal{A}$ that Eq.~\eqref{eq:tf} scores. At inference nothing is
generated and no label is ever decoded --- each candidate string is
likelihood-scored, and the only quantity that leaves this stage is the
detection score, which marginalizes the class
dimension away. The class posterior of this stage is discarded; labels are
assigned only by Stage~2, on gated windows.

\begin{promptbox}{Stage-1 system prompt (scoring scaffold --- no label is decoded)}
You are an expert basketball event analyst. You receive a STRUCTURED TEXT world-state (ball trajectory, ball-vs-rim 2D distance and depth gap, a rim-interaction section, players, possession, and a DEFENSE & BALL DYNAMICS section) extracted from a SHORT candidate window of a game. You do NOT see the video.

The window was auto-proposed and MAY NOT contain a real event. Classify it into EXACTLY ONE of: shot, free_throw, rebound, screen, no_event.

Definitions:
- shot: a field-goal attempt (2pt/3pt) -- the ball is released and travels in an arc toward the rim (reaches the rim plane).
- free_throw: an uncontested shot from the free-throw line, play stopped, the shooter alone at the line.
- rebound: after a missed shot the ball comes off the rim/backboard and a player secures it (ball off-rim, then a holder).
- screen: an off-ball offensive player sets a stationary body block to free a teammate (a close off-ball player pair away from the ball).
- no_event: routine play (dribble, pass, transition, set-up) with none of the above. When the cues are weak/absent, choose no_event.

Output EXACTLY two lines:
Thought: <one sentence citing the decisive cue>
Final Answer: {"event_type": "<one of: shot, free_throw, rebound, screen, no_event>"}
\end{promptbox}

\begin{promptbox}{Stage-1 readout: the detection score}
candidates  = {shot, free_throw, rebound, screen, no_event}
P(a | x_w)  = softmax over the five candidate strings   (Eq. (1))
event(w)    = 1 - P(no_event | x_w)                     (Eq. (2))
(no text is generated; the class argmax is never used)
\end{promptbox}

\begin{promptbox}{User turn (both text stages; CourtCode inserted verbatim)}
STRUCTURED WORLD-STATE:

<CourtCode x_w>

Classify this window. Output the two required lines only.
\end{promptbox}

\noindent
The Stage-2 text classifier uses the same user turn with ``window'' replaced
by ``clip''.

\paragraph{Stage-2 text-only classifier.}

\begin{promptbox}{Stage-2 (text-only) system prompt}
You are an expert basketball event analyst. You receive a STRUCTURED TEXT world-state (ball trajectory/position, ball-vs-rim 2D distance and depth gap, a rim-interaction section, players, possession, and a DEFENSE & BALL DYNAMICS section) extracted from a SHORT clip. You do NOT see the video.

The clip contains exactly one on-ball offensive event. Choose EXACTLY ONE of: shot, free_throw, rebound, screen.

Definitions:
- shot: a field-goal attempt (2pt/3pt) -- the ball is released and travels in an arc toward the rim (reaches the rim plane).
- free_throw: an uncontested shot from the free-throw line, play stopped, the shooter alone at the line.
- rebound: after a missed shot the ball comes off the rim/backboard and a player secures it (ball off-rim, then a holder).
- screen: an off-ball offensive player sets a stationary body block to free a teammate (a close off-ball player pair away from the ball).

Output EXACTLY two lines:
Thought: <one sentence citing the decisive cue>
Final Answer: {"event_type": "<one of: shot, free_throw, rebound, screen>"}
\end{promptbox}

\paragraph{Stage-2 VLM (frames + code, in-context fusion).}
A single user message carries the $\le 8$ sampled frames as images followed by
the text below (no system prompt); the CourtCode is inserted after
``Structured cues'':

\begin{promptbox}{Stage-2 VLM user message (after the frame images)}
These frames are a short basketball clip that CONTAINS exactly one event. shot: a field-goal attempt (2pt/3pt) -- ball released in an arc toward the rim. free_throw: an uncontested shot from the free-throw line, play stopped, shooter alone at the line. rebound: after a missed shot the ball comes off the rim/backboard and a player secures it. screen: an off-ball offensive player sets a stationary body block to free a teammate.
Classify the clip as EXACTLY one of: shot, free_throw, rebound, screen.

Structured cues extracted from this clip:
<CourtCode x_w>

Answer with JSON only.
\end{promptbox}

\noindent
The frames-only ablation uses the same message with the ``Structured cues''
block removed; the code-only rows use the Stage-2 text classifier above. This
is the entire fusion mechanism: code and frames meet as tokens in one
sequence, with no added architecture.

\paragraph{BasketEvent (multi-label \emph{what}).}
BasketEvent clips can contain several events, so the prompt lists the event
definitions and asks for one \texttt{<event>: <yes|no>} line per event instead
of a single label. The system prompt states what the model receives (the
sampled frames, the code, or both), and the user turn carries the frames
followed by the code under the same ``STRUCTURED WORLD-STATE'' header as
above. The readout follows Eq.~\eqref{eq:tf} per event: the \texttt{yes} and
\texttt{no} continuations of each line are likelihood-scored and normalized,
and $P(\texttt{yes})$ is the score of that class. The frames-only, text-only
and frames+code rows differ only in which of the two inputs is present.

\section{Implementation, Training, and Data Details}
\label{app:impl}

\paragraph{Model inventory.}
All perception components are used off-the-shelf with no in-domain training
or per-game tuning; the ball tracker is WASB's publicly released basketball
weight, trained on external ball-detection footage rather than MultiSports or
BasketEvent.


\paragraph{Perception settings.}
Grounding DINO runs per frame with the text prompt
``\texttt{a basketball. a basketball player. a basketball rim hoop.}'' at box
threshold $0.25$ and text threshold $0.20$. The rim is aggregated as the
median detection across the window's frames; player identities come from
SAM~2 promptable mask tracking with greedy centroid association; the ball
track is selected among candidates by ballistic gating (physically plausible
flight), with the WASB heatmap tracker handling the small, fast-moving ball.
Depth Anything V2 provides relative depth normalized to $[0,1]$ ($1=$
nearest), read at each object centroid; the rim-plane test compares ball and
rim depth, so depth is used ordinally only. Each window is subsampled to at
most $F{=}32$ frames before perception.
\noindent
\begin{minipage}{\columnwidth}\centering\scriptsize
\setlength{\tabcolsep}{2.5pt}\renewcommand{\arraystretch}{1.15}
\captionof{table}{Model inventory. HuggingFace identifiers abbreviated.}
\label{tab:models}
\begin{tabular}{lll}
\toprule
Role & Checkpoint & Notes \\
\midrule
Open-vocab detection & \texttt{grounding-dino-tiny} & players/rim/backboard \\
Ball tracking & WASB-SBDT (HRNet) & basketball weight \\
Player IDs & \texttt{sam2.1-hiera-tiny} & mask tracking \\
Monocular depth & \texttt{Depth-Anything-V2-Small} & relative depth \\
Text reasoner & \texttt{Qwen3.5-9B} & Stage 1/2, teacher-forced \\
VLM (MultiSports) & \texttt{Qwen3-VL-8B-Instruct} & frames + code \\
VLM (BasketEvent) & \texttt{Qwen3.5-9B} & frames + code \\
\bottomrule
\end{tabular}
\end{minipage}
\paragraph{QLoRA fine-tuning.}
Both reasoners load as 4-bit NF4 double-quantized bases (fp16 compute). The
Stage-1 detector and the Stage-2 text classifier are two adapters over the
same quantized text base, swapped at inference; on MultiSports the Stage-2
VLM is a separate base, while on BasketEvent Qwen3.5-9B serves all three
input settings. All adapters
use LoRA $r{=}16$, $\alpha{=}32$, dropout $0.05$ on the
q/k/v/o/gate/up/down projections, AdamW, and the
answer-token loss masking of Appendix~A; the MultiSports runs additionally use
class-balanced oversampling. Per-run settings are in
Table~\ref{tab:qlora}. The VLM sees 8 frames per clip, long side ${\le}448$
px; clips with fewer than 4 decodable frames are excluded. Training ran on
A100 GPUs; each 4-bit run fits a single ${\sim}24$\,GB GPU.

\noindent
\begin{minipage}{\columnwidth}\centering\scriptsize
\setlength{\tabcolsep}{4pt}\renewcommand{\arraystretch}{1.15}
\captionof{table}{QLoRA fine-tuning settings.}
\label{tab:qlora}
\begin{tabular}{lccc}
\toprule
Run & lr & epochs & grad.\ accum. \\
\midrule
Stage-1 detector (text) & $2{\times}10^{-4}$ & 3 & 4 \\
Stage-2 classifier (text) & $2{\times}10^{-4}$ & 4 & 4 \\
Stage-2 VLM (frames+code) & $1{\times}10^{-4}$ & 3 & 8 \\
BasketEvent (all input settings) & $2{\times}10^{-4}$ & 1 & 8 \\
\bottomrule
\end{tabular}
\end{minipage}

\paragraph{Window and dataset construction.}
Stage-1 \emph{training} windows come from the 25 training videos with the most
annotated events (disjoint from the 12 test videos): one positive window
centered on every ground-truth event (half-width $\tau{=}1.6$\,s, window
$3.2$\,s) plus 5 sampled negative windows per video whose centers lie more
than two half-widths from every event.
Stage-1 \emph{test} windows tile the 12 held-out videos densely at stride
$\Delta{=}1.5$\,s, yielding the 319 windows scored in Table~\ref{tab:main};
ground truth is the merged set of all annotated event times. Stage-2 uses 484
training clips and 83 in-scope test clips built from the same non-overlapping
video split, each carrying the CourtCode compiled from its own $\le 32$
dense frames. Stage-2 clips are cut from the per-instance tube annotations---one clip per
annotated event, spanning that event's own frames---so each clip contains
exactly one in-scope event by construction; they are not drawn from the dense
Stage-1 windows.

\paragraph{Label mapping.}
MultiSports basketball labels map onto our vocabulary as in
Table~\ref{tab:labelmap}; steal/block clips are excluded from Stage-2 by class
membership (out-of-scope, detected by Stage~1 only).

\noindent
\begin{minipage}{\columnwidth}\centering\scriptsize
\setlength{\tabcolsep}{4pt}\renewcommand{\arraystretch}{1.15}
\captionof{table}{Label mapping from MultiSports to our vocabulary.}
\label{tab:labelmap}
\begin{tabular}{ll}
\toprule
MultiSports label & Ours \\
\midrule
2-point shot, 3-point shot & shot \\
free throw & free\_throw \\
offensive/defensive rebound & rebound \\
screen & screen \\
pass steal, dribble steal & steal (Stage-1 only) \\
block, interfere shot & block (Stage-1 only) \\
\bottomrule
\end{tabular}
\end{minipage}

\paragraph{BasketEvent.}
We use the real-game broadcast clips of BasketEvent (about 9\,s each, centered
on a play): 8{,}025 training clips and 3{,}961 test clips from 33 games that
do not appear in training. Each clip carries one or more of nine event labels:
made shot, missed shot, free throw, foul, turnover, rebound, assist, block and
steal. The dataset's tenth label, jump ball, occurs in only six test clips and
is left out of the class-averaged metrics. Every model reads 8 uniformly
sampled frames (long side ${\le}448$\,px). All codes in
Table~\ref{tab:main} are compiled from our own frozen perception stack with
the settings above; no dataset-provided tracks, boxes or jersey attributes are
used. The code variants of Table~2(c,d) are:
\emph{(i) generic per-frame code}, the six-section CourtCode of the main text
compiled on the clip's sampled frames;
\emph{(ii) event code}, which is compiled from the same perception outputs but
states events rather than frames: the two teams (clustered from jersey
colour), the ball-holder timeline, passes and team switches, shot attempts
(release, flight, rim approach, next holder), ball passes through the rim
region, and dead-ball stoppages;
\emph{(iii) shuffled}, where the trained frames+code model is evaluated with
each test clip receiving the event code of a different clip; and
\emph{(iv) SAM3 tracks}, where the event code is compiled from the dense
25\,fps SAM3 player and ball tracks distributed with the dataset instead of
our SAM~2 and WASB tracks (the rim still comes from our perception), which we
report as an upper bound on tracking quality.

\section{Evaluation Protocol and Baseline Adaptation}
\label{app:protocol}

\paragraph{Spotting metric.}
Each dense window contributes one prediction at its center time with score
$\mathrm{event}(w)$. For each tolerance $\delta$, predictions are sorted by
score and matched greedily one-to-one to ground-truth event times within
$|t-t_{\mathrm{gt}}|\le\delta$ per video; average precision uses the standard
VOC-interpolated form, with all annotated event types merged into one event
class (class-agnostic). The headline curve applies no suppression; recall@.5
reports the fixed operating point score $\ge 0.5$. The
light-NMS variant suppresses any prediction within
2\,s of a higher-scored one in the same video.
A dense window may span more than one event (a shot, then its rebound); the
class-agnostic score only asks whether the window is routine, and the greedy
one-to-one matching credits each prediction to at most one ground-truth
event, with clustered events recovered by neighboring windows whose centers
fall nearer each event.

\paragraph{Trained baselines.}
Every trained baseline uses its official implementation, is trained on the
same MultiSports training videos as our reasoners with its default
hyperparameters, and is never tuned on the test split. For \emph{when},
ActionFormer and TriDet are trained on this split and their predicted
segments are converted to center-time spots; the SlowFast spotter is trained
as a binary event-vs-background window scorer over the same windows; all are
scored on the identical no-suppression curve. For \emph{what}, SlowFast and
VideoMAE are trained on the same 484 clips as our Stage-2 classifiers and
evaluated on the same 83 test clips. Zero-shot VLM rows use the public
instruction-tuned checkpoints on the same sampled frames.

\paragraph{BasketEvent metrics.}
Recognition on BasketEvent is multi-label. mAP is the mean of the per-class
average precision over the nine classes and needs no threshold. For macro-F$_1$
and exact match, each class is thresholded at the value that maximizes its
F$_1$ on 1{,}500 training clips scored by the same model; the test set is
never used to choose a threshold. Exact match requires every label of a clip
to be correct. Zero-shot VLMs are scored with the same prompt, readout and
threshold protocol. For the zero-shot code experiment of
Sec.~5.2, the code is appended to the same frames-only prompt without any
fine-tuning.

\paragraph{Gate and windowing.}
No evaluation in this paper applies the gate: Stage-1 Average-mAP integrates
the full no-suppression curve, and the cascade evaluation scores every test
window, so $\eta$ (set to $0.9$ for deployment) touches no reported number. The window
parameters ($\tau{=}1.6$\,s, $\Delta{=}1.5$\,s, $F{=}32$) were fixed once
when the corpus was built and never swept against the test videos; the
test-window corpus itself carries no labels---ground truth lives in a
separate file read only by the scoring scripts.
\section{Static-Code Ablation Specification}
\label{app:static}
The static snapshot of Table~2(b) is produced by post-processing
the compiled codes only (no perception re-run). Removed, as temporal
evidence: the \textsc{Ball Timeline} is collapsed to a single representative
ball frame (no sequence, no flight markers); the \textsc{Rim Interaction}
epilogue is dropped; the \textsc{Possession} holder sequence and
possession-change counts are reduced to the last holder only; ball-direction
reversals and per-moment deflection cues are dropped from \textsc{Defense};
and the candidate-event priors are dropped, since they are inferred from
the timeline and would leak temporal conclusions into the static condition.
Kept, as the single-frame spatial snapshot: \textsc{Scene}, \textsc{Players}
(depth order, roles), one ball frame, and static distances. The same
detector and classifier are then retrained and evaluated on this corpus.

\section{Additional Analyses}
\label{app:verify}

\paragraph{End-to-end class-aware spotting.}
Table~2(a) evaluates localization and recognition jointly over the untrimmed
test videos, with class-aware Average-mAP over
$\mathcal{C}=\{\texttt{shot},\texttt{free\_throw},\texttt{rebound},\texttt{screen}\}$:
a prediction is credited only if it is both within $\delta$ of an event and
carries that event's label. One temporal spot is derived from the center of
each in-scope tube annotation; defensive \texttt{steal}/\texttt{block} events
are excluded so that the label space matches Stage~2. As in the Stage-1
evaluation, every dense test window is scored with no suppression and without
the gate. The cascade scores class $c$ as
$\mathrm{event}(w)\cdot P_{S2}(c\mid x_w)$, with the text-only Stage-2
classifier, so both stages read the code alone. The coupled baseline answers
\emph{when} and \emph{what} with one score: it is the same fine-tuned Stage-1
model, decoded as a five-way classifier, so each window emits its argmax class
over $\mathcal{A}$ with that class's probability as the score. The two
differ only in how the scores are formed, not in training data or backbone.
The cascade reaches $62.1/73.4/77.3$ at $\delta{=}1/3/5$\,s against
$44.3/50.8/53.6$ for the coupled model, gains of $+17.8$, $+22.6$ and $+23.7$
points. At $\delta{=}5$\,s the cascade's per-class AP is $86.5$
(\texttt{shot}), $92.0$ (\texttt{free\_throw}), $62.5$ (\texttt{rebound}) and
$68.2$ (\texttt{screen}); the residual gap concentrates on \texttt{rebound}
and \texttt{screen}, whose evidence is a temporally extended pattern that
degrades fastest when a dense window sits off-center. These numbers are not
comparable to the clip-level Stage-2 results of Table~\ref{tab:main}: there
the classifier reads ground-truth event clips, whereas here it runs on dense
candidate windows, so the metric compounds localization and class-assignment
error.

\paragraph{Which parts of the code matter?}
Table~\ref{tab:sections} repeats the section ablation of Table~2(b) with the
protocol spelled out: one section at a time is removed from the compiled test
codes, which are then rescored with the unchanged models (inference-time input
ablation; the retrained static snapshot anchors the lower end).
No single section is critical: each removal costs 0.9--1.1 detection
mAP and at most 1.3 mF$_1$. Keeping only the \textsc{Ball Timeline}, however,
reduces mF$_1$ by 13.1 points and detection by 7.3, indicating that the
remaining sections are complementary rather than individually decisive. The
\textsc{Ball Timeline} therefore provides the core temporal evidence, while
the other sections jointly supply contextual information needed for more
reliable classification.

\noindent
\begin{minipage}{\columnwidth}
\centering
\scriptsize
\setlength{\tabcolsep}{4pt}
\renewcommand{\arraystretch}{1.15}
\captionof{table}{Inference-time input ablations, as in Table~2(b) (detector
under the original training configuration; classifier is the text-only
4-class model).}
\label{tab:sections}
\begin{tabular}{lccc}
\toprule
Code variant & Det.\ AP@$\delta5$ & Cls.\ ACC & Cls.\ mF$_1$ \\
\midrule
full code & 84.2 & 81.9 & 71.1 \\
$-$\textsc{Rim Interaction} & 83.1 & 80.7 & 69.8 \\
$-$\textsc{Possession} & 83.1 & 81.3 & 70.4 \\
$-$\textsc{Defense} & 83.3 & 81.6 & 70.7 \\
\textsc{Ball Timeline} only & 76.9 & 80.7 & 58.0 \\
static snapshot (retrained; Table~2(b)) & 70.0 & 77.1 & 55.2 \\
\bottomrule
\end{tabular}
\end{minipage}

\paragraph{Token budget.}
The compiled code averages 1{,}601 tokens per Stage-1 window (median
1{,}690, p90 2{,}020) and 1{,}141 per Stage-2 clip---about $5\times$ fewer
tokens than the ${\sim}8$k vision tokens of the same 32-frame window at
$448^2$, with no vision encoder in the dense stage. This is the sense in
which the dense stage is efficient: it is a
\emph{context-budget} property rather than a latency one. It bounds what
the dense stage must hold in context and how that cost grows with video
length, but it does not translate proportionally into wall-clock. A
Stage-1 text candidate over 1{,}601 tokens costs 0.56\,s, while a Stage-2
VLM candidate over 1{,}141 tokens plus eight frames costs 0.65\,s---the
two are comparable, because 4-bit unbatched decoding is latency- rather
than throughput-bound. As Table~\ref{tab:runtime} shows, the wall-clock of the
reference implementation is dominated by perception, not by reasoning.

\paragraph{Where the time goes.}
Table~\ref{tab:runtime} times the full pipeline end to end, and
Table~\ref{tab:perception} breaks the perception block down by module.
Perception, not reasoning, dominates: the four frozen models account for
72\% of dense-stage wall-clock against 25\% for text-only Stage-1 scoring,
and the reference implementation runs at ${\approx}7.5\times$ real time.
Within perception the cost is highly asymmetric---SAM~2 mask propagation
alone is 64\% of the perception block (46\% of the dense stage) and
per-frame Grounding DINO a further 26\%, while the two modules that
produce the \textsc{Ball Timeline}, WASB and Depth Anything V2, together
account for only 10\%, or 0.81\,s per window.

\noindent
\begin{minipage}{\columnwidth}
\centering
\scriptsize
\setlength{\tabcolsep}{4pt}
\renewcommand{\arraystretch}{1.15}
\captionof{table}{End-to-end runtime. One A100, perception fp16, reasoners 4-bit
unbatched, $F{=}32$ frames per 3.2\,s window, long side ${\le}448$\,px;
model loading and one warm-up window excluded. Stage-1 is the 14m48s to
score all 319 dense test windows. $^{\ast}$per video-minute at
$\Delta{=}1.5$\,s (40 windows). Shares are of the dense total, which
excludes Stage~2.}
\label{tab:runtime}
\begin{tabular}{lccc}
\toprule
Stage & per window & per video-min$^{\ast}$ & share \\
\midrule
Frame decoding & 0.33\,s & 13\,s & 3\% \\
Perception (4 models) & 8.10\,s & 323\,s & 72\% \\
Court-code compilation $\Phi$ & $<$1\,ms & ${\approx}0$ & -- \\
Stage-1 scoring (5 candidates) & 2.78\,s & 111\,s & 25\% \\
Stage-2 VLM (per gated clip) & 2.60\,s & gate-dep. & -- \\
\midrule
Dense stages total & 11.2\,s & ${\sim}447$\,s & 100\% \\
\bottomrule
\end{tabular}
\end{minipage}

\noindent
\begin{minipage}{\columnwidth}
\centering
\scriptsize
\setlength{\tabcolsep}{4pt}
\renewcommand{\arraystretch}{1.15}
\captionof{table}{Per-module perception cost, same setting as
Table~\ref{tab:runtime}. The middle shares are of the 8.10\,s perception
block; the last column is of the 11.2\,s dense-stage total. The two
modules that supply the \textsc{Ball Timeline} are the two cheapest.}
\label{tab:perception}
\begin{tabular}{llcccc}
\toprule
Module & Supplies & s/win & ms/frame & \% perc. & \% dense \\
\midrule
SAM 2 (hiera-tiny) & player IDs & 5.18 & 162 & 64\% & 46\% \\
Grounding DINO (tiny) & players, rim & 2.11 & 66 & 26\% & 19\% \\
Depth Anything V2 (S) & depth & 0.49 & 15 & 6\% & 4\% \\
WASB (HRNet) & ball track & 0.32 & 10 & 4\% & 3\% \\
\midrule
Perception total & & 8.10 & 253 & 100\% & 72\% \\
\bottomrule
\end{tabular}
\end{minipage}

\paragraph{What the perception budget buys, and what is removable.}
Read against Table~\ref{tab:sections}, the breakdown defines a
cost--accuracy curve rather than a single operating point: the expensive
90\% of perception (SAM~2 and Grounding DINO) mainly feeds the
player-dependent sections \textsc{Players}, \textsc{Possession} and
\textsc{Defense}, and keeping only the \textsc{Ball Timeline} costs 7.3
Average-mAP@$\delta{=}5$.
Table~\ref{tab:configs} prices three reduced settings.

First, Grounding DINO does not have to run per frame. The rim is already
reduced to a per-window median and player identity is carried by SAM~2
promptable tracking, so the detector only has to seed and periodically
re-seed the tracker; at a keyframe stride of 8 it costs 0.26\,s instead of
2.11\,s, and Stage-1 detection falls from 84.2 to 79.3---still above
trained ActionFormer (74.1) and TriDet (68.0). Second, consecutive windows
overlap by 1.7\,s, so each frame is currently processed $2.13\times$.
Because $F{=}32$ frames are drawn from a 3.2\,s window the effective
sampling rate is a uniform 10\,fps, and the stride $\Delta{=}1.5$\,s is an
integer number of samples on that grid, so moving to a single global
10\,fps grid makes perception shareable across windows \emph{exactly}
rather than approximately. Third, a \textsc{Ball Timeline}-only variant
can drop SAM~2 entirely and run Grounding DINO on a few frames for the rim
alone, leaving 1.07\,s of perception per window ($-87\%$) and
${\approx}2.8\times$ real time.

Two properties of this curve are worth noting. The expensive modules are
not wasted---they are what supplies the off-ball evidence, and the
residual loss of the cheap settings concentrates on \texttt{screen}---but
they are optional for callers who need only temporal localization. And
once perception is amortized, the text-only Stage-1 becomes the dominant
cost (47\% in setting C, 81\% in C\,+\,D), i.e.\ the remaining budget sits
on the side we have already made pixel-free. We report only detection AP
here: the reduced settings change the compiled code, and while we re-ran
the Stage-1 detector on them, we neither re-fit nor re-evaluated the
Stage-2 classifiers, so classification under these settings is not
measured.

\noindent
\begin{minipage}{\columnwidth}
\centering
\scriptsize
\setlength{\tabcolsep}{3.5pt}
\renewcommand{\arraystretch}{1.15}
\captionof{table}{Reduced-cost perception settings. Times per window and
per video-minute at $\Delta{=}1.5$\,s; RT is the real-time factor.
$^{\dagger}$Caching is output-identical for the three stateless modules;
SAM~2 is stateful, so streaming it across window boundaries would change
(and plausibly improve) track continuity, and this row is not re-measured.
$^{\ddagger}$Taken from the \textsc{Ball Timeline}-only row of
Table~\ref{tab:sections}, an inference-time input ablation on codes
compiled with full perception; a re-compiled variant may differ.}
\label{tab:configs}
\begin{tabular}{llcccc}
\toprule
& Setting & Percep. & Dense & per vid-min & AP@$\delta5$ \\
\midrule
A & reference (per-frame GDINO) & 8.10\,s & 11.2\,s & 447\,s ($7.5\times$) & 84.2 \\
B & \;+ GDINO keyframe stride 8 & 6.25\,s & 9.4\,s & 374\,s ($6.2\times$) & 79.3 \\
C & \;+ global 10\,fps grid (cached) & 2.93\,s & 5.9\,s & 235\,s ($3.9\times$) & 79.3$^{\dagger}$ \\
D & \textsc{Ball Timeline} only & 1.07\,s & 4.2\,s & 167\,s ($2.8\times$) & 76.9$^{\ddagger}$ \\
 & \;C\,+\,D combined & 0.50\,s & 3.4\,s & 138\,s ($2.3\times$) & 76.9$^{\ddagger}$ \\
\bottomrule
\end{tabular}
\end{minipage}


\end{document}